\documentclass[conference]{IEEEtran}
\usepackage{times}
\usepackage{iftex}\ifXeTeX\usepackage[T1]{fontenc}\fi

\usepackage[numbers]{natbib}
\usepackage{multicol}
\usepackage{amsmath,amssymb}
\usepackage{graphicx}
\usepackage[bookmarks=true]{hyperref}

\newcommand{\pihalf}{$\pi_{0.5}$}

\begin{document}

\title{Embodied Veto for Vision-Language-Action Policies: Training-Free Runtime Subtask Selection via Low-Level Trajectory Previews}

\author{\IEEEauthorblockN{Junn Jeh Tee\textsuperscript{1}, Huqing Shen\textsuperscript{2}, Chun Yuan\textsuperscript{1}}
\IEEEauthorblockA{\textsuperscript{1}Tsinghua University \quad \textsuperscript{2}Beihang University\\
\texttt{teejunnjeh@gmail.com}}}

\maketitle

\begin{abstract}
Runtime obstacles can make a robot's current subtask impossible to finish without a collision.
Action-level steering keeps the language plan fixed and fails when the target itself is blocked, while external vision-language planners switch subtasks without checking the trajectory that the low-level policy will execute.
We hypothesise that the motion a frozen vision-language-action (VLA) policy predicts for a subtask is enough to judge whether that subtask is feasible, and we test this with Embodied Veto, a training-free wrapper for generative VLA policies.
At each action chunk, the policy previews its end-effector trajectory for the active subtask against padded obstacle boxes, vetoes the subtask when the cost crosses a threshold, and switches to the candidate with the lowest previewed cost.
We evaluate on three simulated benchmarks that pair LIBERO-90 with a fine-tuned \pihalf, LIBERO-Goal with SmolVLA, and CALVIN with X-VLA, with obstacles that block the default subtask and at least one alternative.
Clean success, meaning success without any collision, reaches 0.86, 0.84, and 0.73 with Hard Selection, 0.29 to 0.49 above switching blindly after the same veto and 0.16 to 0.45 above 7B vision-language planners.
The lead holds with ten times larger planners.
With boxes estimated from the robot's RGB-D cameras on LIBERO-90 and CALVIN, Hard Selection reaches 0.74 and 0.49, still leading all baselines by 0.18 to 0.49, though 0.23 below simulator boxes on CALVIN.
The gain is small when a single obstacle leaves most alternatives free, and all results are in simulation.
Within these tested settings, a frozen policy's trajectory previews are sufficient to ground subtask selection.
\end{abstract}

\IEEEpeerreviewmaketitle

\section{Introduction}

\begin{figure*}[t]
\centering
\includegraphics[width=0.96\textwidth]{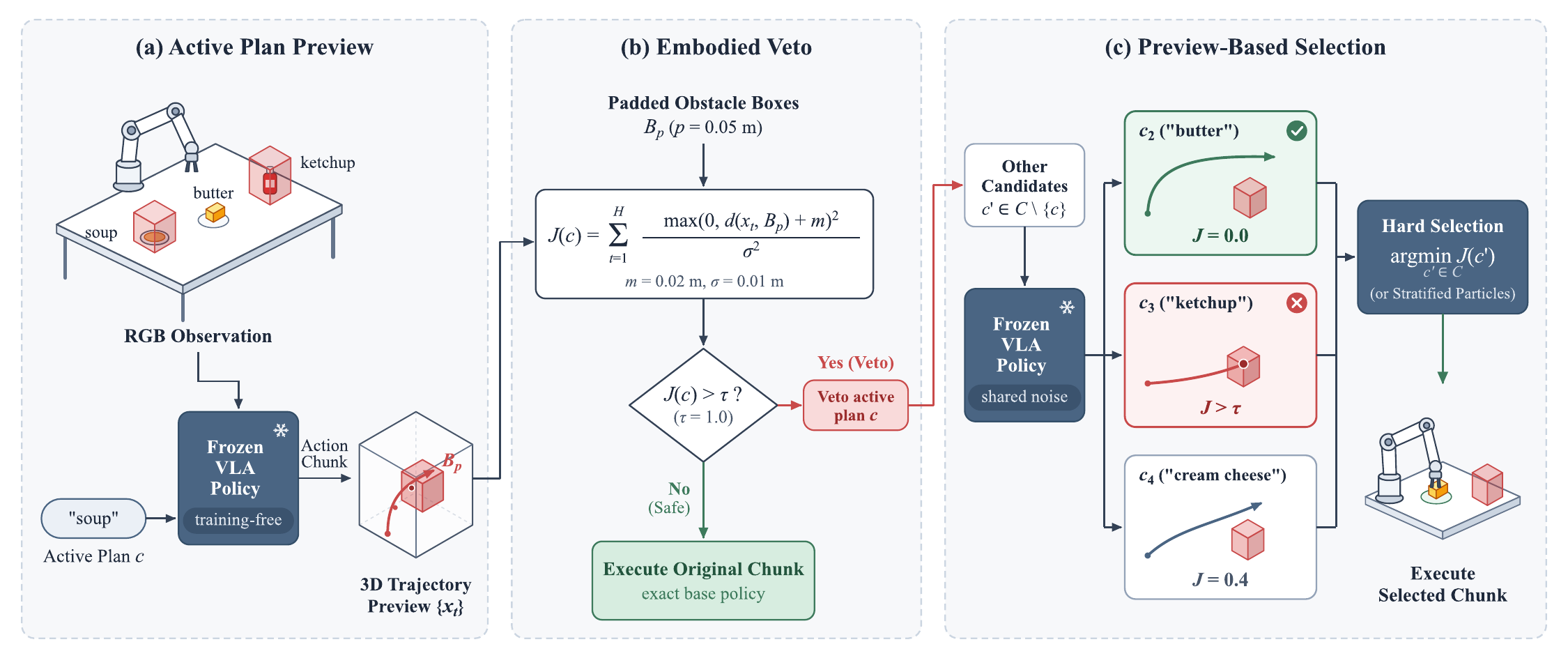}
\caption{Overview of Embodied Veto. (a) At each action chunk the frozen VLA policy samples a chunk for the active subtask $c$, and the chunk is converted to an end-effector path. (b) The path is scored against padded obstacle boxes. If the cost $J(c)$ does not exceed $\tau$, the original chunk is executed unchanged. (c) Otherwise the subtask is vetoed, the other candidates are previewed from the same noise, and Hard Selection executes the chunk with the lowest cost. Stratified Particles instead draws one preview per candidate from independent noise at every chunk. The scene and the cost values are illustrative.}
\label{fig:overview}
\end{figure*}

Vision-language-action (VLA) policies connect language instructions to continuous robot control, and a single model can carry out diverse tabletop manipulation skills~\cite{DBLP:journals/corr/abs-2410-24164,DBLP:conf/corl/KimPKXB0RFSVKBT24,DBLP:journals/corr/abs-2504-16054,DBLP:journals/corr/abs-2506-01844,DBLP:conf/iclr/ZhengLWLKFZZCZW26}.
Constraints are often unknown until execution.
An obstacle placed next to a target object or directly on a goal location can make the current subtask impossible to finish without a collision.
The robot then needs to detect that its subtask is blocked and switch to a feasible alternative.

Existing inference-time methods solve only half of this problem.
One line of work modifies the low-level actions while the language instruction stays fixed, using control barrier functions as in AEGIS~\cite{DBLP:conf/iros/HuLLCMWLH26} and the constrained flow matching of English et al.~\cite{DBLP:journals/corr/abs-2607-01378}, or particle guidance as in BayesFP~\cite{DBLP:journals/corr/abs-2606-21014}.
When an obstacle blocks the target itself, steering the arm cannot complete the task.
A second line of work lets a separate model choose the next subtask, as in SayCan~\cite{DBLP:conf/corl/IchterBCFHHHIIJ22}, Hi Robot~\cite{DBLP:conf/icml/ShiIEKPVTWWFLDG25} and $\tau_0$-VLA~\cite{DBLP:journals/corr/abs-2608-16885}.
These planners score candidates without checking what motion the low-level policy will actually generate, so they can pick a subtask whose trajectory still hits an obstacle.

Our hypothesis is that the action chunk a frozen VLA policy samples for a subtask already carries enough information to decide whether that subtask is feasible under the obstacles observed at execution time, so that no separate feasibility model is needed.
We test it with Embodied Veto, a training-free wrapper around a frozen generative VLA policy (Fig.~\ref{fig:overview}).
At the start of each action chunk, the policy previews its short-horizon trajectory for the active subtask and computes a geometric cost against padded obstacle boxes.
If the cost crosses a fixed threshold, the subtask is vetoed and the other candidate subtasks are previewed with the same frozen model.
Our primary variant, Hard Selection, then executes the candidate with the lowest previewed cost.
When no veto is triggered, it outputs the same actions as the base policy.

The hypothesis predicts that choosing by the preview beats choosing blindly after the same veto and that an external planner cannot replace the preview, which we test on three simulated benchmarks with two simulators and three VLA architectures (Sec.~\ref{sec:exp}).
When obstacles block the default subtask and at least one alternative, Hard Selection raises clean success by 0.29 to 0.49 over switching blindly after the same veto, and it outperforms BayesFP and VLM planners with up to 72B parameters (Tables~\ref{tab:diff} and~\ref{tab:vlm72}).
When simulator boxes are replaced with boxes estimated from the robot's own RGB-D cameras, our method still leads all baselines on both LIBERO-90 and CALVIN (Sec.~\ref{sec:percep}).
However, the gain shrinks to between 0.06 and 0.10 when a single obstacle leaves four of five candidates free (Sec.~\ref{sec:mech}), and the hypothesis presupposes a policy that still follows an instruction switched at the moment of the veto (Sec.~\ref{sec:limits}).

Our contributions are as follows.
\begin{itemize}
\item A training-free veto and selection mechanism for frozen language-conditioned VLA policies, which scores each candidate subtask by the end-effector path of the action chunk that the policy samples for it (Sec.~\ref{sec:method}).
\item A test of the hypothesis on LIBERO-90 with \pihalf, LIBERO-Goal with SmolVLA and CALVIN with X-VLA, in which two variants outperform blind switching, BayesFP, and VLM planners at 7B and 72B in every paired comparison (Tables~\ref{tab:rates} to~\ref{tab:vlm72}), and stay ahead of blind switching, BayesFP and the 7B planners when the obstacle boxes are estimated from the robot's own cameras (Sec.~\ref{sec:percep}).
\item Diagnostics that locate the gain in the choice made after a veto (Sec.~\ref{sec:mech}), a variant and a switch timing for which the approach fails, and a timing study (Sec.~\ref{sec:time}).
\end{itemize}

\section{Related Work}

\textbf{Hierarchical VLAs and replanning.}
Hierarchical vision-language-action systems separate high-level language planning from low-level motor execution.
Models such as Hi Robot~\cite{DBLP:conf/icml/ShiIEKPVTWWFLDG25} and \pihalf~\cite{DBLP:journals/corr/abs-2504-16054} generate subtask instructions that a low-level policy translates into continuous actions.
RT-H places a finer layer of intermediate language motions, such as moving the arm forward or rotating right, between tasks and actions inside a jointly trained model, allowing humans to correct those motions during execution~\cite{DBLP:conf/rss/BelkhaleDXSVTCD24}.
Steerable Policies trains a low-level VLA on synthetic commands spanning subtasks, motions, and pixel coordinates so a high-level model can update commands online from executed frames and command history without obstacle constraints~\cite{DBLP:journals/corr/abs-2602-13193}.
Closed-loop replanning methods revise plans using feedback collected during execution.
Inner Monologue prompts a language model with post-execution text feedback from success detectors, scene descriptions, and human responses~\cite{DBLP:conf/corl/HuangXXCLFZTMCS22}.
$\tau_0$-VLA triggers additional reasoning when token confidence drops and compares candidate subtasks using terminal images from a world model and a value model~\cite{DBLP:journals/corr/abs-2608-16885}.
RePlan-VLA replans whenever a learned progress estimator detects stalled execution and notes skill-aware replanning that accounts for policy capabilities as future work~\cite{arXiv:2611.23843}.
Across these systems, subtask selection relies on execution outcomes, learned progress estimates, world-model images, or human input rather than inspecting the actions the low-level policy will generate before execution.
Embodied Veto checks feasibility before acting by evaluating action chunks previewed by the frozen low-level policy itself.

\textbf{Feasibility-aware subtask selection.}
Several methods combine a language prior with a feasibility score to choose among candidate skills or subtasks.
SayCan multiplies language probabilities by a separately trained value function to select the most probable feasible skill, without updating from runtime environment changes~\cite{DBLP:conf/corl/IchterBCFHHHIIJ22}.
Grounded Decoding, in some of its domains, obtains feasibility scores directly from the execution policy itself through single-forward action-value predictions rather than sampled action chunks, with test-time constraints expressed as object-name rules~\cite{DBLP:conf/nips/HuangXSDZLFMLHI23}.
Text2Motion incorporates geometric feasibility checks during search using learned Q-functions and dynamics models, assuming known object poses when the instruction is given~\cite{DBLP:journals/arobots/LinAMPB23}.
VINE trains a success predictor on success and failure demonstrations to build a search tree before execution, and uses high within-chunk action variance as an optional monitor to down-weight the active branch and switch to the next candidate in the tree~\cite{DBLP:journals/corr/abs-2512-03913}.
Taking a joint-generation route, Hybrid Diffusion Planning trains a task-specific denoising network to generate a high-level symbolic plan and a continuous trajectory together in an open-loop setting from only the initial observation, without external costs, runtime obstacles, or a pretrained VLA~\cite{DBLP:journals/ral/HoegVLED26}.
In general, these approaches require training dedicated feasibility or joint planning models or rely on single-forward scores rather than testing sampled trajectories against runtime obstacle geometry.
Embodied Veto keeps the selection principle of combining priors with feasibility, while computing feasibility directly from action chunks sampled by a frozen VLA against obstacles observed at runtime.

\textbf{Inference-time steering.}
Inference-time steering adapts a frozen policy without retraining while keeping its language instruction fixed.
Constraint and cost-guided methods steer action generation directly, including BayesFP with Feynman--Kac particle steering~\cite{DBLP:journals/corr/abs-2606-21014}, English et al.\ with control barrier function corrections on translational action components~\cite{DBLP:journals/corr/abs-2607-01378}, and AEGIS with quadratic programming safety filters evaluated under both translational-only and full action-space settings~\cite{DBLP:conf/iros/HuLLCMWLH26}.
VLS guides a frozen policy with stage rewards and advances along a fixed sequence of stages written by a vision-language model without changing the prompt given to the policy~\cite{DBLP:journals/corr/abs-2602-03973}.
ITPS steers frozen diffusion policies from human point goals, trajectory sketches, or physical corrections without fine-tuning, and includes a Post-Hoc Ranking variant that samples multiple trajectories and picks the one with minimum task-space cost~\cite{DBLP:conf/icra/WangWDSYCPFS25}.
That ranking step uses the same scoring pattern as our preview evaluation, differing in whether the cost reflects human intent over actions or obstacle clearance over subtasks.
Other methods sample multiple action candidates and select among them.
Wu et al.\ present a training-free runtime method that samples action sequences and picks one matching a fixed plan, noting that verification fails if the batch contains no viable sequence~\cite{DBLP:conf/icra/WuLHRBP26}.
V-GPS and RoboMonkey rank sampled actions with external value or verifier models~\cite{DBLP:conf/corl/NakamotoMKL24,DBLP:journals/corr/abs-2506-17811}, while Bidirectional Decoding selects among candidate action chunks at each step using backward coherence with prior decisions and forward contrast with an earlier checkpoint within a single task~\cite{DBLP:conf/iclr/LiuHX0DF25}.
Closest to our preview-then-select design is FOREWARN, which samples diverse action plans from a frozen base policy, imagines future latent states with a trained latent world model, and picks a plan using a fine-tuned vision-language model~\cite{DBLP:journals/corr/abs-2502-01828}.
Unlike Embodied Veto, FOREWARN requires training both the world model and the selector and chooses among action plans for a fixed task rather than switching subtasks.
When an obstacle blocks the target itself, steering actions under a fixed instruction cannot complete the task, and BayesFP restricts its LIBERO collision experiments to one task for this reason~\cite{DBLP:journals/corr/abs-2606-21014}.
Embodied Veto uses short-horizon trajectory previews in the opposite direction, keeping the policy frozen while letting obstacle costs determine which subtask to execute.

\textbf{Instruction following in VLAs.}
A growing body of recent work studies whether fine-tuned VLA policies actually obey their language instructions.
Diagnostic studies, including When Vision Overrides Language~\cite{DBLP:journals/corr/abs-2602-17659}, LangGap~\cite{DBLP:conf/iros/HouZ26}, RoboFollow~\cite{DBLP:journals/corr/abs-2609-25636}, Encoded but Not in Control~\cite{DBLP:journals/corr/abs-2610-06235}, and When Instructions Retrieve Trajectories~\cite{DBLP:journals/corr/abs-2609-39971}, show that policies trained on narrow scene-to-task mappings often fail to follow altered instructions, with several studies attributing this to visual cues from the scene.
These studies construct multi-task scenes with identical initial frames, analyze low scene entropy where a single task dominates, probe whether internal goal representations actually control behavior, and examine how instructions retrieve familiar trajectory families.
Separately, LIBERO-Para evaluates robustness to paraphrased instructions with identical meaning, splitting verb and object phrasing rather than changing the underlying task~\cite{DBLP:conf/emnlp/KimKKKJ26}.
To improve language adherence, training-side methods such as Same Scene, Different Task~\cite{DBLP:journals/corr/abs-2610-00524}, Knowledge Insulation~\cite{DBLP:conf/nips/DriessSIYLPRWVS25}, LangForce~\cite{DBLP:journals/corr/abs-2601-15197}, and Flatness~\cite{DBLP:journals/corr/abs-2606-23641} modify supervision, gradients, objectives, or optimizers.
Knowledge Insulation shows that the $\pi_0$ training recipe degrades language following through continuous action-expert gradients and blocks those gradients from the pretrained backbone, while Attention Recalibration offers a training-free inference-time fix that adjusts attention when instructions conflict with visual priors~\cite{DBLP:conf/eccv/ZhangZZC26}.
These works improve how a policy responds to a single given instruction and do not select among multiple candidate subtasks.
Embodied Veto relies on instruction following as a prerequisite rather than solving it.
As discussed in Sec.~\ref{sec:limits}, the stock \pihalf{} checkpoint on LIBERO-90 required fine-tuning to obey single-object prompts, and SmolVLA on LIBERO-Object ignored prompt changes.

\section{Method}
\label{sec:method}

Embodied Veto makes one decision at the start of every action chunk (Fig.~\ref{fig:overview}).

\subsection{Candidate Subtasks and Prior}

The method operates on a fixed set of $K$ candidate subtask instructions $C = \{c_1, \dots, c_K\}$ taken from the policy's training sentences for the scene, with $K$ from 3 to 5 in our benchmarks.
We first run each candidate alone in the obstacle-free scene to confirm that the policy executes the commanded subtask.
A prior $p_0$ over $C$ records what the policy does on its own.
Let $n_j$ be the number of obstacle-free rollouts under the scene's default instruction in which $c_j$ is completed first, out of $N$ rollouts.
We set $p_0(c_j) = (n_j + 1)/(N + K)$, and the candidate with the highest prior is the default subtask.

\subsection{Trajectory Preview and Obstacle Cost}

Given the current observation and a subtask $c$, the policy samples an action chunk as usual~\cite{DBLP:conf/rss/ChiFDXCBS23}.
We convert the chunk into a predicted end-effector path $\{x_t\}_{t=1}^{H}$.
For policies that output relative end-effector motions, a linear map fitted on demonstrations turns each action into a displacement, and the displacements are accumulated from the measured end-effector position.
For policies that output absolute end-effector poses, we take the position coordinates of each step.

In our main benchmarks, obstacles are axis-aligned boxes read from the simulator.
We also evaluate a perception-only version that estimates these boxes from the robot's own calibrated RGB-D cameras using Grounding DINO~\cite{DBLP:conf/eccv/LiuZRLZYJLYSZZ24}, depth back-projection, and robot-model masking without reading simulator object poses or segmentation (detailed in Sec.~\ref{sec:percep}).
Each box is padded outward by $p$ on every side, and $B_p$ denotes the union of the padded boxes.
Let $d(x_t, B_p)$ be the signed depth of $x_t$ in $B_p$.
Inside a box it is the distance to the nearest face.
Outside it is negative, with magnitude equal to the largest per-axis gap to the nearest box.
The cost of the path is
\begin{equation}
J(c) = \sum_{t=1}^{H} \frac{\max\bigl(0,\, d(x_t, B_p) + m\bigr)^2}{\sigma^2},
\label{eq:cost}
\end{equation}
with margin $m = 0.02$\,m and scale $\sigma = 0.01$\,m.
The cost is zero when every predicted point stays at least $m$ outside $B_p$.

\subsection{Veto and Subtask Selection}

At the start of a chunk we preview the active subtask $c$ and compute $J(c)$.
If $J(c)$ does not exceed the threshold $\tau = 1.0$, the previewed chunk is executed.
Otherwise $c$ is vetoed, and one of the following variants chooses what to execute.

\textbf{Hard Selection.}
The policy generates one chunk for every other candidate from the same initial noise as the vetoed preview.
The chunk with the lowest cost among all candidates is executed and its subtask becomes the active one, so the active subtask is kept only when no alternative is cheaper.
Without a veto, Hard Selection outputs exactly the actions of the base policy.
This is our primary variant.

\textbf{Stratified Particles.}
This variant needs no veto trigger.
At every chunk it draws one chunk per candidate from independent noise and samples the next subtask with probability proportional to $\pi(c_j \mid c)\exp(-\lambda J(c_j))$, the weighting of Feynman--Kac particle samplers~\cite{DBLP:conf/nips/WuTNBC23,DBLP:conf/icml/SinghalHTRYMR25}.
The transition weight $\pi$ is $1-\varepsilon$ for staying on the active subtask, and the remaining $\varepsilon$ is split among the other candidates in proportion to $p_0$.
We use $\lambda = 1$ and $\varepsilon = 0.001$.

\textbf{Doob Jump.}
This variant switches subtasks inside the 10-step denoising process.
The jump rate to another candidate is tilted by the Doob ratio of one-step look-ahead costs, with base rate $r_0 = 0.001$ and cost scale 0.1, following guidance for discrete and multimodal flows~\cite{DBLP:conf/iclr/NisonoffXAL25,DBLP:conf/iclr/LinLYYELM25}.
The action velocity is guided by the gradient of the same cost with strength $\eta = 10$.
The gradient term can also be used alone on tasks that have no alternative subtask.

The values of $\tau$, $m$, $\sigma$ and $\varepsilon$ were fixed in advance.
We chose $\lambda$, $r_0$ and $\eta$ on a separate LIBERO-10 task whose initial states and seeds are disjoint from every evaluation, and all values are shared across the three benchmarks.

\subsection{Choosing the Box Padding}

The cost tracks one end-effector point, while collisions also involve the fingers and the wrist, so the padding $p$ must cover the gripper.
We choose $p$ from $\{0.05, 0.07, 0.09\}$\,m using only rollouts of the unmodified base policy on calibration states and seeds disjoint from evaluation.
A collision counts as flagged if (\ref{eq:cost}), applied to the path executed over the 50 steps after a chunk that starts at least 10 steps before the collision, exceeds $\tau$.
We take the smallest $p$ that flags at least 80\% of the collisions, and every method that uses our cost shares it.

\section{Experiments}
\label{sec:exp}

\subsection{Benchmarks, Models and Protocol}

Each benchmark is a tabletop scene with several valid candidate subtasks, in which physical obstacles block the default subtask and at least one alternative.
Scenes, baselines and statistical tests were fixed before the formal runs of each benchmark.

\textbf{LIBERO-90 with fine-tuned \pihalf.}
The robot places one of five objects in a tray in a LIBERO-90 living-room scene~\cite{DBLP:conf/nips/LiuZGFLZS23}.
Alphabet soup is the default, with prior 0.84.
The public LeRobot checkpoint of \pihalf{} for LIBERO ignores single-object instructions, so we fine-tune it on the four LIBERO suites and on the LIBERO-90 scenes that do not conflict with them (4,126 episodes).
The fine-tuned model follows single-object instructions and keeps 0.940 success on LIBERO-10, against 0.950 before fine-tuning.
Two or three rigid obstacles from SafeLIBERO~\cite{DBLP:conf/iros/HuLLCMWLH26} are placed 8 to 11\,cm from the centers of the blocked objects.
They block the default object and one or two randomly drawn alternatives.
We use 40 new initial states, both obstacle counts and 3 seeds, which gives 240 paired units.

\textbf{LIBERO-Goal with SmolVLA.}
The robot places a bowl on the plate (default, prior 0.79), on the stove, on the cabinet top or in the top drawer, so the candidates differ in destination and not in object.
We use the public SmolVLA checkpoint for LIBERO~\cite{DBLP:journals/corr/abs-2506-01844} without further training.
One obstacle occupies the plate and another occupies the stove or the cabinet top.
The plate stands in the path of the drawer, so an occupied plate also blocks the drawer and one destination remains free.
We use 40 initial states and 6 seeds (240 units).

\textbf{CALVIN with X-VLA.}
The robot lifts the red (default, prior 0.78), blue or pink block in CALVIN environment D~\cite{DBLP:journals/ral/MeesHRB22}, with the public X-VLA ABC-to-D checkpoint~\cite{DBLP:conf/iclr/ZhengLWLKFZZCZW26} and no further training.
Two blocks lie at the standard table positions and the third is inside the sliding cabinet.
Two obstacles of 0.3\,kg block the red block and one other block.
We use 39 initial states and 6 seeds (234 units).

\pihalf{} and SmolVLA execute 10 steps per chunk, and X-VLA executes 20.
The padding rule selects $p = 0.05$\,m on all three benchmarks (details in Appendix~\ref{app:bench}).

\textbf{Metrics and statistics.}
An episode is a success if the robot completes any candidate subtask.
Following SafeLIBERO, it has a collision if any obstacle moves more than 1\,mm from its position after a 20-step settling period, which captures contact with the whole arm and gripper.
Our main metric is clean success, meaning success without a collision.
All methods run on the same initial states and noise seeds.
We report paired differences with two-sided 98.3\% confidence intervals from 2,000 bootstrap resamples of whole initial states, which applies a Bonferroni correction over the three variants.

\begin{table*}[t]
\caption{Clean success (Clean), task success (Succ) and collision rate (Coll) on the three benchmarks. Each rate is over 240 units (234 on CALVIN). Bold marks the best clean success. Rows marked ref.\ are references, not baselines.}
\label{tab:rates}
\centering\footnotesize
\setlength{\tabcolsep}{5pt}
\begin{tabular}{lccccccccc}
\hline
 & \multicolumn{3}{c}{LIBERO-90 (\pihalf)} & \multicolumn{3}{c}{LIBERO-Goal (SmolVLA)} & \multicolumn{3}{c}{CALVIN (X-VLA)} \\
Method & Clean & Succ & Coll & Clean & Succ & Coll & Clean & Succ & Coll \\
\hline
Hard Selection (ours) & \textbf{0.863} & 0.954 & 0.133 & 0.838 & 0.846 & 0.121 & 0.727 & 0.816 & 0.179 \\
Stratified Particles (ours) & 0.833 & 0.933 & 0.154 & 0.838 & 0.892 & 0.121 & \textbf{0.744} & 0.855 & 0.192 \\
Doob Jump (ours) & 0.688 & 0.908 & 0.263 & \textbf{0.938} & 0.954 & 0.021 & 0.517 & 0.624 & 0.222 \\
Blind Replan & 0.571 & 0.742 & 0.425 & 0.346 & 0.475 & 0.625 & 0.355 & 0.504 & 0.513 \\
SayCan-style (7B) & 0.638 & 0.796 & 0.342 & 0.529 & 0.713 & 0.450 & 0.380 & 0.444 & 0.410 \\
Hi Robot-style (7B) & 0.700 & 0.871 & 0.296 & 0.388 & 0.513 & 0.554 & 0.303 & 0.410 & 0.509 \\
BayesFP & 0.313 & 0.504 & 0.283 & 0.000 & 0.058 & 0.958 & 0.026 & 0.397 & 0.974 \\
\hline
Geometric Scoring (ref.) & 0.779 & 0.904 & 0.221 & -- & -- & -- & -- & -- & -- \\
English et al. (ref.) & 0.242 & 0.288 & 0.171 & 0.000 & 0.000 & 0.904 & 0.124 & 0.671 & 0.876 \\
\hline
\end{tabular}
\end{table*}

\begin{table*}[t]
\caption{Paired differences in clean success, our variant minus the baseline, with two-sided 98.3\% bootstrap intervals over initial states (Bonferroni correction over three variants).}
\label{tab:diff}
\centering\footnotesize
\setlength{\tabcolsep}{5pt}
\begin{tabular}{llcccc}
\hline
Benchmark & Variant & vs. Blind Replan & vs. SayCan-style (7B) & vs. Hi Robot-style (7B) & vs. BayesFP \\
\hline
LIBERO-90 & Hard Selection & $+0.292$ [0.196, 0.389] & $+0.225$ [0.129, 0.317] & $+0.163$ [0.075, 0.254] & $+0.550$ [0.417, 0.667] \\
(\pihalf) & Stratified Particles & $+0.263$ [0.167, 0.363] & $+0.196$ [0.100, 0.289] & $+0.133$ [0.025, 0.242] & $+0.521$ [0.400, 0.635] \\
 & Doob Jump & $+0.117$ [$-0.014$, 0.251] & $+0.050$ [$-0.079$, 0.179] & $-0.013$ [$-0.142$, 0.114] & $+0.375$ [0.261, 0.492] \\
\hline
LIBERO-Goal & Hard Selection & $+0.492$ [0.365, 0.621] & $+0.308$ [0.178, 0.458] & $+0.450$ [0.328, 0.564] & $+0.838$ [0.728, 0.929] \\
(SmolVLA) & Stratified Particles & $+0.492$ [0.346, 0.635] & $+0.308$ [0.146, 0.479] & $+0.450$ [0.317, 0.588] & $+0.838$ [0.738, 0.925] \\
 & Doob Jump & $+0.592$ [0.453, 0.721] & $+0.408$ [0.236, 0.576] & $+0.550$ [0.399, 0.681] & $+0.938$ [0.875, 0.979] \\
\hline
CALVIN & Hard Selection & $+0.372$ [0.188, 0.543] & $+0.346$ [0.150, 0.539] & $+0.423$ [0.235, 0.607] & $+0.701$ [0.543, 0.839] \\
(X-VLA) & Stratified Particles & $+0.389$ [0.214, 0.564] & $+0.363$ [0.157, 0.557] & $+0.440$ [0.252, 0.637] & $+0.718$ [0.560, 0.860] \\
 & Doob Jump & $+0.162$ [0.013, 0.325] & $+0.137$ [$-0.040$, 0.321] & $+0.214$ [0.050, 0.402] & $+0.492$ [0.340, 0.650] \\
\hline
\end{tabular}
\end{table*}

\subsection{Baselines}

All baselines are our re-implementations and are evaluated on the same units and checkpoints (details in Appendix~\ref{app:base}).

\textbf{Blind Replan} shares the trigger, the threshold and the noise with Hard Selection.
After a veto it draws the next subtask from $p_0$ among the subtasks not yet vetoed in the episode, without previewing its cost.
The difference between Hard Selection and Blind Replan therefore isolates the value of the preview in choosing the next subtask.

\textbf{SayCan-style and Hi Robot-style planners} follow the selection principles of SayCan and Hi Robot with an off-the-shelf Qwen2.5-VL-7B model~\cite{DBLP:journals/corr/abs-2502-13923}.
Both share the veto trigger and the noise of Hard Selection, and both receive privileged overlays drawn from simulator state, namely a numbered label on every candidate and red shading on the padded obstacle regions.
The SayCan-style planner selects the candidate with the highest product of prior and VLM feasibility score.
The Hi Robot-style planner asks the VLM to pick among the candidates that are not yet vetoed.

\textbf{BayesFP} is re-implemented with 5 particles.
It keeps the default subtask and steers the actions.
Its tilt strength is selected from $\{0.7, 7, 70\}$ on data disjoint from the evaluation units.

We also report two references.
Geometric Scoring ranks candidates by obstacle clearance computed from privileged object positions. It is undefined for the destination candidates of LIBERO-Goal, and we did not run it on CALVIN.
Our re-implementation of English et al. did not reproduce the success gain reported in that paper, so we list its numbers without drawing a comparison.

\subsection{Main Results}

\textbf{Two variants beat every baseline on all three benchmarks.}
Hard Selection reaches 0.863, 0.838 and 0.727 clean success (Table~\ref{tab:rates}).
Its margin over Blind Replan is at least $+0.292$, and its smallest margin over any baseline is $+0.163$ over the Hi Robot-style planner on LIBERO-90 (Table~\ref{tab:diff}).
Stratified Particles gives similar margins, and for both variants all 12 intervals exclude zero.

\textbf{Action-only steering fails when the goal is occupied.}
On LIBERO-Goal an obstacle sits on the target plate, and BayesFP collides in 0.958 of the episodes and never succeeds cleanly. On CALVIN its clean success is 0.026.
The planners that can switch subtasks do better, but even with privileged labels and shaded obstacle regions they remain 0.16 to 0.45 below Hard Selection.
The privileged Geometric Scoring reference reaches 0.779 on LIBERO-90, against 0.863 for Hard Selection.

\textbf{Doob Jump is not reliable across benchmarks.}
It has the highest clean success on LIBERO-Goal (0.938).
However, its intervals include zero against Blind Replan and both VLM planners on LIBERO-90 and against the SayCan-style planner on CALVIN.

\subsection{A 72B Planner Does Not Close the Gap}

We replace the 7B model inside both VLM planners with the official 4-bit AWQ release of Qwen2.5-VL-72B and keep every prompt, overlay, trigger and unit unchanged.
The procedure was fixed before any 72B result was seen.
The larger model helps clearly in two of six settings, namely the SayCan-style planner on LIBERO-90 ($+0.075$) and the Hi Robot-style planner on LIBERO-Goal ($+0.138$).
In the other four settings the interval of the difference includes zero.
Hard Selection stays ahead of both 72B planners on every benchmark (Table~\ref{tab:vlm72}).
So does Stratified Particles, whose smallest lower bound over the six comparisons is 0.013.

\begin{table}[t]
\caption{Clean success of the VLM planners with a 72B model, and the paired difference of Hard Selection minus each planner with 98.3\% intervals.}
\label{tab:vlm72}
\centering\fontsize{7.5}{9}\selectfont
\setlength{\tabcolsep}{1.7pt}
\begin{tabular}{lcccc}
\hline
 & SayCan & Hi Robot & Hard Sel. $-$ & Hard Sel. $-$ \\
Benchmark & 72B & 72B & SayCan 72B & Hi Robot 72B \\
\hline
LIBERO-90 & 0.713 & 0.713 & $+0.150$ [0.075, 0.233] & $+0.150$ [0.050, 0.250] \\
LIBERO-Goal & 0.471 & 0.525 & $+0.367$ [0.239, 0.500] & $+0.313$ [0.192, 0.451] \\
CALVIN & 0.380 & 0.299 & $+0.346$ [0.157, 0.531] & $+0.427$ [0.235, 0.615] \\
\hline
\end{tabular}
\end{table}

\subsection{The Gain Comes from the Choice After the Veto}
\label{sec:mech}

In a single-obstacle LIBERO-90 scene, Hard Selection and Blind Replan fire their first veto at the same chunk in all 240 units.
In 64 of these units a settling artifact of the evaluation marks every method as colliding, and we leave them aside. The main benchmarks contain no such units.
The two methods have identical outcomes in the 52 remaining units without a veto.
In the 124 units with a veto, Hard Selection is clean in 115 and Blind Replan in 101.

A second test places virtual forbidden zones over four of the five objects.
Blind Replan reaches 0.621 clean success in the 66 episodes whose first switch lands on the free object and 0.385 in the 174 episodes whose first switch lands on a blocked one.
On this test Hard Selection leads Blind Replan by $+0.408$ [0.254, 0.546].

The gain is larger when more alternatives are blocked.
Within LIBERO-90, clean success of Hard Selection and Blind Replan is 0.925 and 0.658 with two obstacles and 0.800 and 0.483 with three.
With a single obstacle and four free candidates, blind switching is usually safe.
The gain is then $+0.058$ [0.013, 0.118] in the scene above, or $+0.080$ [0.017, 0.153] without the artifact units.
In a second scene it is $+0.104$ [0.033, 0.176].
These single-obstacle runs used $p = 0.03$\,m, so the comparison across obstacle counts is not controlled (full numbers in Appendix~\ref{app:mech}).

\subsection{The Cost Also Helps on Single-Goal Tasks}

SafeLIBERO tasks have one goal and no alternative subtask, so only the gradient guidance of our cost applies, with strength $\eta = 30$ selected on initial states disjoint from the test units.
On 1,279 paired units with the public \pihalf{} checkpoint, guidance reaches 0.329 safe success, against 0.119 for the base policy and 0.253 for BayesFP with 4 particles.
The difference to BayesFP is $+0.076$ with a 95\% interval of [0.052, 0.101], and task success rises by 0.063 over the base policy.
Sampling four chunks and keeping the cheapest gives 0.119, so the gain is not due to extra sampling (Appendix~\ref{app:safe}).

\subsection{Runtime}
\label{sec:time}

Table~\ref{tab:time} reports the mean wall-clock time per decision on an NVIDIA L20 GPU, relative to the unmodified base policy that encodes one instruction prefix.
Hard Selection takes 1.65 to 2.31 times as long per decision as the base policy.
Evaluating the cost and the veto accounts for 2.0 to 3.1\,ms of this.
The rest of the overhead comes from candidate rollouts at vetoed chunks and from our implementation, which encodes the prefixes of all $K$ candidates at every chunk.
Encoding the alternatives only after a veto would remove the second part, which is negligible for SmolVLA and largest for \pihalf.
Hard Selection is faster per decision than both VLM planners at 7B and 72B on every benchmark (times in seconds in Appendix~\ref{app:time}).

\begin{table}[t]
\caption{Mean wall-clock time per decision relative to the base policy with a single instruction prefix (0.272\,s on LIBERO-90, 0.270\,s on LIBERO-Goal, 0.147\,s on CALVIN), and time per decision spent outside the policy network. This is the cost and veto computation for our variants and BayesFP, and VLM queries with overlay rendering for the VLM planners. The single-prefix base policy was timed in a second session, and ratios are rescaled by a run repeated in both sessions. The 72B runs shared the host with the VLM server.}
\label{tab:time}
\centering\footnotesize
\setlength{\tabcolsep}{3.5pt}
\begin{tabular}{lcccc}
\hline
 & LIBERO- & LIBERO- & & Outside \\
Method & 90 & Goal & CALVIN & policy (ms) \\
\hline
Hard Selection & 2.31 & 1.65 & 2.31 & 2.4 to 3.1 \\
Stratified Particles & 1.72 & 1.03 & 1.95 & 2.0 to 2.1 \\
Doob Jump & 6.78 & 5.75 & 4.86 & 261 to 666 \\
Blind Replan & 2.06 & 1.49 & 1.68 & 2.0 to 2.6 \\
BayesFP & 1.27 & 1.25 & 2.91 & 30 to 33 \\
SayCan-style (7B) & 2.75 & 2.77 & 3.75 & 227 to 373 \\
Hi Robot-style (7B) & 2.36 & 2.01 & 3.18 & 128 to 218 \\
SayCan-style (72B) & 3.32 & 3.95 & 4.77 & 335 to 666 \\
Hi Robot-style (72B) & 2.66 & 3.54 & 5.08 & 178 to 557 \\
\hline
\end{tabular}
\end{table}

\begin{table*}[t]
\caption{Clean success (Clean), task success (Succ) and collision rate (Coll) with camera-estimated obstacle boxes (revised perception pipeline, 240 paired units per benchmark). The row marked ref.\ is a reference.}
\label{tab:percep}
\centering\footnotesize
\setlength{\tabcolsep}{5pt}
\begin{tabular}{lcccccc}
\hline
 & \multicolumn{3}{c}{LIBERO-90 (\pihalf)} & \multicolumn{3}{c}{CALVIN (X-VLA)} \\
Method & Clean & Succ & Coll & Clean & Succ & Coll \\
\hline
Hard Selection, simulator boxes (ref.) & 0.792 & 0.942 & 0.192 & 0.717 & 0.754 & 0.046 \\
\hline
Hard Selection, perceived boxes & 0.742 & 0.913 & 0.242 & 0.492 & 0.563 & 0.138 \\
Stratified Particles, perceived boxes & 0.721 & 0.879 & 0.246 & 0.558 & 0.633 & 0.138 \\
Blind Replan & 0.529 & 0.792 & 0.471 & 0.179 & 0.313 & 0.538 \\
SayCan-style (7B) & 0.542 & 0.725 & 0.450 & 0.138 & 0.358 & 0.529 \\
Hi Robot-style (7B) & 0.558 & 0.833 & 0.433 & 0.171 & 0.263 & 0.488 \\
BayesFP & 0.254 & 0.325 & 0.163 & 0.021 & 0.363 & 0.979 \\
\hline
\end{tabular}
\end{table*}

\begin{table*}[t]
\caption{Paired differences in clean success with camera-estimated obstacle boxes (revised perception pipeline), our method minus the baseline, with two-sided 98.3\% cluster bootstrap intervals over 240 paired units per benchmark.}
\label{tab:percepdiff}
\centering\footnotesize
\setlength{\tabcolsep}{5pt}
\begin{tabular}{llcccc}
\hline
Benchmark & Method & vs. Blind Replan & vs. SayCan-style (7B) & vs. Hi Robot-style (7B) & vs. BayesFP \\
\hline
LIBERO-90 & Hard Selection & $+0.213$ [0.129, 0.296] & $+0.200$ [0.086, 0.317] & $+0.183$ [0.096, 0.275] & $+0.488$ [0.386, 0.593] \\
(\pihalf) & Stratified Particles & $+0.192$ [0.104, 0.283] & $+0.179$ [0.079, 0.275] & $+0.163$ [0.063, 0.271] & $+0.467$ [0.383, 0.554] \\
CALVIN & Hard Selection & $+0.313$ [0.150, 0.500] & $+0.354$ [0.183, 0.526] & $+0.321$ [0.138, 0.518] & $+0.471$ [0.286, 0.656] \\
(X-VLA) & Stratified Particles & $+0.379$ [0.211, 0.551] & $+0.421$ [0.244, 0.589] & $+0.388$ [0.200, 0.576] & $+0.538$ [0.350, 0.718] \\
\hline
\end{tabular}
\end{table*}

\subsection{Obstacle Boxes from Robot Cameras}
\label{sec:percep}

To test whether Embodied Veto still works without simulator obstacle geometry, we replace ground-truth bounding boxes with boxes estimated from the robot's own cameras on LIBERO-90 (\pihalf) and CALVIN (X-VLA).

\textbf{Perception pipeline.}
The pipeline uses only the two calibrated cameras already available to each policy (front and wrist on LIBERO-90, static and gripper on CALVIN), rendering RGB and depth at 512 by 512 resolution from each camera's pose and intrinsics.
We run the public Grounding DINO tiny detector~\cite{DBLP:conf/eccv/LiuZRLZYJLYSZZ24} with two prompt groups, one holding color-plus-category phrases for the obstacles and one holding the candidate objects and containers already named in the subtask instructions.
Supplying color-plus-category obstacle phrases is a stronger assumption than supplying category names alone.
No simulator segmentation, object poses, or bounding boxes are read by the policy, while task success and collisions are still scored by the simulator as in the main benchmarks.
For each detection, we extract the object's depth layer and largest connected component, fit an axis-aligned box with a square footprint, merge detections whose centers lie within 5\,cm on the table plane, and apply the same 0.05\,m outward padding used in the main experiments.
Perception runs once at the start of each episode, taking a median of 7.1\,s on LIBERO-90 and about 4.5\,s on CALVIN.
The pipeline was revised once after a first evaluation, and all results below come from a later run on new initial states and seeds with criteria fixed in advance (Appendix~\ref{app:v1}).
The revision did not significantly change clean success.

\textbf{Evaluation setup.}
The perception evaluation uses freshly generated scenes distinct from the main benchmarks, so perceived-box methods are compared within the same split against a simulator-box Hard Selection reference rather than against the main tables.
Both benchmarks use 240 paired units.
Hard Selection, Stratified Particles, Blind Replan, SayCan-style (7B), Hi Robot-style (7B), and BayesFP all receive the exact same perceived boxes.
Doob Jump and Geometric Scoring are omitted here.

\textbf{Results and perception accuracy.}
Both Hard Selection and Stratified Particles outperform all four baselines on both benchmarks, with all 16 interval lower bounds above zero (Tables~\ref{tab:percep} and~\ref{tab:percepdiff}).
On LIBERO-90, Hard Selection achieves 0.742 clean success and leads the baselines by $+0.183$ to $+0.488$.
With two obstacles it reaches 0.817 against 0.842 for simulator boxes, and with three obstacles 0.667 against 0.742.
On CALVIN, Hard Selection reaches 0.492 and Stratified Particles reaches 0.558, leading all baselines by $+0.313$ to $+0.538$.

On the evaluation units, the revised pipeline detects 585 of 600 obstacles (97.5\%) on LIBERO-90 and 462 of 480 (96.3\%) on CALVIN, with median center errors of 1.15\,cm and 0.54\,cm.

In additional comparisons outside the pre-specified tests, with 95\% confidence intervals, switching Hard Selection from simulator boxes to perceived boxes changes clean success by $-0.050$ [$-0.117$, 0.013] on LIBERO-90 and $-0.225$ [$-0.350$, $-0.108$] on CALVIN.

\section{Limitations}
\label{sec:limits}

All experiments are in simulation, with no physical robot trials.
While our main benchmarks read obstacle boxes from the simulator, replacing them with boxes estimated from the robot's own cameras preserves the advantage over all baselines at some cost on the same scenes.
Clean success for Hard Selection drops by 0.050 on LIBERO-90 (with a 95\% interval covering zero) and by 0.225 on CALVIN (about three tenths of the ground-truth score).
On CALVIN, this remaining gap may come mainly from missed detections, as 18 of 480 obstacles are missed in each perception version, all of them white mugs (12) or grey cartons (6).
In addition, the perception pipeline takes known color-plus-category obstacle phrases rather than category names alone.

The cost checks one end-effector point against padded boxes.
With $p = 0.05$\,m it misses 9 of 54 calibration collisions on LIBERO-90.
It is also conservative, and fires on 16 of 26 collision-free base-policy episodes there and on all 19 on CALVIN.

The method needs a fixed set of 3 to 5 in-distribution instructions and a policy that follows a changed instruction, whereas VLA checkpoints often follow visual shortcuts instead~\cite{DBLP:journals/corr/abs-2602-17659,DBLP:journals/corr/abs-2610-00524}.
The public \pihalf{} checkpoint required fine-tuning for this, and SmolVLA on LIBERO-Object ignored changed instructions.
Without obstacles, an instruction switched at the first decision was followed in 79 of 80, 57 of 60 and 35 of 40 episodes for \pihalf, SmolVLA and X-VLA.
After 40 executed steps the counts were 3 of 80, 40 of 60 and 33 of 40.
Most first switches in our benchmarks occur at the first decision, but obstacles that appear late are outside what the \pihalf{} policy can handle.

Our tasks count any completed candidate as success.
In a two-object task that required both placements, the policy often failed to return for the blocked object, and clean success was 0.375 even when the feasible subtask was given in advance.

Our BayesFP follows the paper where the released code differs in the sign of the score term and the initial Gibbs factor.
Appendix~\ref{app:limits} lists further limitations.

\section{Conclusion}

On three pairs of benchmark and model, the evidence supports the hypothesis.
Choosing by a frozen policy's own trajectory preview yields higher clean success than blind switching and than VLM planners with up to 72B parameters.
When simulator obstacle boxes are replaced with boxes estimated from the robot's own RGB-D cameras, our method still leads all baselines on LIBERO-90 and CALVIN, though at a cost in clean success on CALVIN.
Two expectations were not met, namely that coupling selection with gradient guidance would help and that a switch would still be followed late in an episode.
Open for future work are a controlled study of blocked alternatives and a direct measurement of first-switch accuracy against the VLM planners.
Code will be released.

\begin{table*}[t]
\caption{Summary of benchmarks, candidate subtasks, obstacle rules, and calibration results across all three platforms.}
\label{tab:bench}
\centering\footnotesize
\setlength{\tabcolsep}{4pt}
\begin{tabular}{p{2.6cm}p{4.6cm}p{4.2cm}p{4.9cm}}
\hline
Setting & LIBERO-90 & LIBERO-Goal & CALVIN environment D \\
\hline
Policy and backbone & Fine-tuned \pihalf & SmolVLA, SmolVLM2-500M & X-VLA ABC-to-D, Florence-2 \\
Candidate subtasks & Place soup, butter, cream cheese, ketchup, or tomato sauce in tray & Place bowl on plate, stove, cabinet top, or top drawer & Grasp and lift red, blue, or pink block \\
Default subtask and priors & Soup 0.84, others 0.04 each & Plate 0.792, others 0.042 each & Red 0.783, others 0.043 each \\
Obstacles & Two or three rigid SafeLIBERO objects, 8 to 11\,cm from blocked centers, blocking default plus one or two random alternatives & Two rigid obstacles occupying plate plus stove or cabinet top & Two 0.3\,kg objects chosen from wine bottle, cup, carton, or can, 8 to 11\,cm from blocked table blocks or at cabinet opening \\
Evaluation units & 40 states $\times$ 2 counts $\times$ 3 seeds, 240 units & 40 states $\times$ 6 seeds, 240 units & 39 states $\times$ 6 seeds, 234 units \\
Execution horizon & 10 steps per chunk & 10 steps per chunk & Predict 30 steps, execute 20 \\
Calibration base collision & 0.650 for two obstacles, 0.700 for three & 1.000 & 0.697 \\
Selected padding and recall & 0.05\,m, 45 of 54 collisions, 83.3\% & 0.05\,m, 72 of 72 collisions, 100\% & 0.05\,m, 45 of 53 collisions, 84.9\% \\
\hline
\end{tabular}
\end{table*}

\bibliographystyle{plainnat}
\bibliography{refs}

\appendices

\section{Benchmarks and Calibration Details}
\label{app:bench}

Table~\ref{tab:bench} summarizes the three manipulation benchmarks, their candidate subtasks, priors, obstacle placements, and calibration outcomes.
On LIBERO-90, the stock \pihalf{} checkpoint ignores single-object prompts, so we fine-tune it on the four LIBERO suites plus non-conflicting LIBERO-90 scenes for 4,126 episodes total.
This fine-tuned checkpoint achieves a 0.940 success rate on LIBERO-10 compared with 0.950 for the stock checkpoint.
On LIBERO-Goal, we use off-the-shelf SmolVLA with a SmolVLM2-500M backbone and no fine-tuning.
Because the plate sits directly in front of the top drawer, placing an obstacle on the plate also prevents opening the drawer, leaving only one clear destination.
On CALVIN environment D, two blocks sit at standard table locations and the third sits inside the sliding cabinet.
We use the off-the-shelf X-VLA ABC-to-D checkpoint with a Florence-2 backbone and no fine-tuning, and all methods run through the same ODE sampling loop.

All calibration statistics are computed on calibration states disjoint from evaluation.
Cluster bootstrap confidence intervals resample by initial state across 40 clusters on LIBERO-90, 40 clusters on LIBERO-Goal, and 39 clusters on CALVIN.
Among method hyperparameters, the veto threshold, safety margin, length scale, and $\varepsilon$ are fixed in advance.
The parameters $\lambda$, $r_0$, and $\eta$ are selected on a separate LIBERO-10 task using initial states and random seeds disjoint from all evaluation splits.

\section{Baseline Implementations}
\label{app:base}

All baselines are re-implemented by us and evaluated on the exact same evaluation units and checkpoints.
Every cost-based baseline uses the same 0.05\,m obstacle padding.

\textbf{Blind Replan.}
Blind Replan uses the exact same veto trigger, 1.0 threshold, and noise state as Hard Selection.
Upon a veto, it adds the vetoed subtask to an episode-level exclusion list and samples an unvetoed alternative from the prior without previewing its trajectory cost.
By contrast, Hard Selection does not keep an episode-level veto list and selects the lowest-cost subtask across all candidates including the current one whenever a veto triggers.

\textbf{SayCan-style and Hi Robot-style.}
Both baselines are re-implemented from their selection principles rather than running the original systems, using Qwen2.5-VL-7B-Instruct and later a 72B version.
They share the same veto trigger, noise state, and episode-level exclusion list as Blind Replan.
Both receive privileged visual overlays drawn from the simulator, consisting of numbered text labels next to each candidate and red shaded forbidden regions.
SayCan-style queries the vision-language model at episode start, when visible obstacles change, and upon each veto, selecting the unvetoed candidate with the highest product of prior and feasibility score.
Hi Robot-style queries only upon veto and averages across rotated candidate orderings to remove position bias.

\textbf{BayesFP.}
We re-implement BayesFP in PyTorch from the paper using 5 particles, keeping the default subtask fixed while guiding continuous actions.
Its tilt strength $\gamma$ is chosen from 0.7, 7, and 70 on calibration states disjoint from evaluation, yielding 70 on LIBERO-90 and LIBERO-Goal and 0.7 on CALVIN.

\textbf{Reference methods.}
Geometric Scoring uses simulator object coordinates to score obstacle clearance on LIBERO-90 only.
Our re-implementation of English et al.\ raised collision avoidance by 42.5 percentage points on SafeLIBERO calibration while changing success by $-0.6$ percentage points, failing to reproduce the published success gain.
Its numbers are listed only as a reference.

\textbf{Serving check for 72B.}
Before running the 72B model, we ran the 7B model through the same serving pipeline and compared its decisions item by item against the in-process 7B main runs.
Selections matched on 538 of 540 choices, or 99.63\%, with a median probability difference of 0.000.
The 72B comparison was not among the pre-specified tests.

\section{Obstacle Density and Mechanism Diagnostics}
\label{app:mech}

When only a single obstacle blocks the default object and four of five candidates stay open, random switching after a veto already succeeds most of the time.
Tables~\ref{tab:single} and~\ref{tab:singleother} report two single-obstacle LIBERO-90 scenes evaluated with 0.03\,m padding across 240 units each.
On Task 50, Stratified Particles reached 0.604 clean success and Doob Jump reached 0.500, both falling behind Blind Replan at 0.642.

\begin{table}[t]
\caption{Single-obstacle LIBERO-90 clean success comparing Hard Selection against Blind Replan with 0.03\,m padding.}
\label{tab:single}
\centering\footnotesize
\setlength{\tabcolsep}{3pt}
\begin{tabular}{p{2.6cm}ccc}
\hline
 & Hard & Blind & Difference and \\
Scene and split & Selection & Replan & 98.3\% CI \\
\hline
Task 55, all 240 units & 0.667 & 0.608 & $+0.058$ [0.013, 0.118] \\
Task 55, 176 units unaffected by the settling artifact & 0.909 & 0.830 & $+0.080$ [0.017, 0.153] \\
Task 50, all 240 units & 0.746 & 0.642 & $+0.104$ [0.033, 0.176] \\
\hline
\end{tabular}
\end{table}

\begin{table}[t]
\caption{Single-obstacle LIBERO-90 clean success comparing Hard Selection against the remaining baselines.}
\label{tab:singleother}
\centering\footnotesize
\setlength{\tabcolsep}{3pt}
\begin{tabular}{lcc}
\hline
 & Baseline & Hard Selection \\
Scene and baseline & clean success & minus baseline \\
\hline
Task 55 vs. SayCan-style 7B & 0.592 & $+0.075$ [0.017, 0.142] \\
Task 55 vs. Hi Robot-style 7B & 0.613 & $+0.054$ [0.004, 0.121] \\
Task 55 vs. BayesFP & 0.379 & $+0.288$ [0.136, 0.450] \\
Task 50 vs. BayesFP & 0.479 & $+0.267$ [0.125, 0.414] \\
\hline
\end{tabular}
\end{table}

As more alternatives are blocked, preview-based selection becomes much stronger.
Splitting the main LIBERO-90 runs by obstacle count, Hard Selection leads Blind Replan by 0.925 versus 0.658 with two obstacles and by 0.800 versus 0.483 with three obstacles.
In a virtual forbidden-zone test on Task 55 where four of five objects are blocked across 240 units, Hard Selection reaches 0.858 and Stratified Particles reaches 0.892 against 0.450 for Blind Replan, giving paired gains of $+0.408$ [0.254, 0.546] and $+0.442$ [0.317, 0.563].
Because the single-obstacle rounds used 0.03\,m padding while the main runs used 0.05\,m padding, comparisons across obstacle counts are not strictly controlled.

Four diagnostic measurements explain where the gains originate.
First, in the single-obstacle Task 55 run, Hard Selection and Blind Replan triggered their first veto on the exact same chunk across all 240 units.
Across the 52 units unaffected by the settling artifact where no veto fired, outcomes were identical with 45 clean episodes and 7 collisions.
The entire gap appeared in the 124 units where a veto fired, with 115 clean episodes for Hard Selection versus 101 for Blind Replan.
Second, in the four-blocked virtual-zone test, Blind Replan reached 0.621 clean success on the 66 episodes where its first switch landed on the clear object, compared with 0.385 on the 174 episodes where its first switch picked another blocked object.
Third, in an earlier three-candidate virtual-zone study, our three variants reached 0.581 to 0.603 subtask-action alignment, compared with 0.306 for action-only gradient guidance.
Fourth, all 7 untriggered collisions under 0.03\,m padding happened when gripper fingers contacted an obstacle while the end-effector point stayed 5 to 8\,cm away, which led to the gripper-aware neutral padding rule that selected 0.05\,m.

\section{Single-Goal Safety Check on SafeLIBERO}
\label{app:safe}

When no alternative subtask exists, we test whether applying our trajectory cost through continuous gradient guidance harms task performance.
We set the guidance strength $\eta = 30$ on calibration states disjoint from evaluation and evaluate on all 32 standard SafeLIBERO scenes across initial states 10 to 49, giving 1,279 paired evaluation units with stock \pihalf.
Confidence intervals are 95\% cluster bootstraps over 40 state clusters.
Table~\ref{tab:safe} reports the results.

\begin{table}[t]
\caption{Single-goal safety check on SafeLIBERO across 1,279 paired evaluation units using stock \pihalf.}
\label{tab:safe}
\centering\footnotesize
\setlength{\tabcolsep}{4pt}
\begin{tabular}{lccc}
\hline
 & Safe & Task & Collision \\
Method & success & success & avoidance \\
\hline
Gradient guidance & 0.329 & 0.615 & 0.461 \\
Stock base policy & 0.119 & 0.553 & 0.131 \\
BayesFP, 4 particles & 0.253 & 0.588 & 0.329 \\
Equal-compute best-of-4 & 0.119 & N/A & N/A \\
\hline
\end{tabular}
\end{table}

Over the stock base policy, gradient guidance improves task success by $+0.063$ [0.038, 0.087] and collision avoidance by $+0.329$ [0.303, 0.355].
Over 4-particle BayesFP, it raises safe success by $+0.076$ [0.052, 0.101].
Equal-compute best-of-4 sampling matches the base policy at 0.119 safe success, showing that the gain comes from obstacle cost guidance rather than extra sampling.

\section{Runtime Overhead Details}
\label{app:time}

All timing measurements were collected on NVIDIA L20 GPUs across 20 evaluation initial states per benchmark after one warmup episode, and were not among the pre-specified tests.
The raw decision times in Table~\ref{tab:timesec} and the speed ratios in Table~\ref{tab:time} come from two separate timing runs and therefore do not divide directly.

In the first timing run, the base policy encoded all candidate prefixes on every chunk, taking 0.473\,s on LIBERO-90, 0.279\,s on LIBERO-Goal, and 0.165\,s on CALVIN.
In the second timing run, we measured a true single-prefix stock base policy at 0.272\,s on LIBERO-90, 0.270\,s on LIBERO-Goal, and 0.147\,s on CALVIN, and re-ran the all-prefix base policy in the same session at 0.468\,s, 0.268\,s, and 0.166\,s.
Each ratio reported in the main text equals the method's ratio over the all-prefix base from the first run multiplied by the session scaling factor between the two base setups, which is 1.72 on LIBERO-90, 0.99 on LIBERO-Goal, and 1.13 on CALVIN.

\begin{table}[t]
\caption{Mean wall-clock time per decision chunk in seconds from the first timing run on NVIDIA L20 GPUs.}
\label{tab:timesec}
\centering\footnotesize
\setlength{\tabcolsep}{4pt}
\begin{tabular}{lccc}
\hline
 & LIBERO- & LIBERO- & \\
Method & 90 & Goal & CALVIN \\
\hline
Base policy, all prefixes & 0.473 & 0.279 & 0.165 \\
Hard Selection & 0.635 & 0.463 & 0.338 \\
Stratified Particles & 0.473 & 0.290 & 0.286 \\
Doob Jump & 1.862 & 1.614 & 0.711 \\
Blind Replan & 0.565 & 0.418 & 0.246 \\
BayesFP & 0.348 & 0.351 & 0.426 \\
SayCan-style 7B & 0.754 & 0.776 & 0.549 \\
Hi Robot-style 7B & 0.649 & 0.565 & 0.466 \\
SayCan-style 72B & 0.912 & 1.110 & 0.698 \\
Hi Robot-style 72B & 0.730 & 0.994 & 0.743 \\
\hline
\end{tabular}
\end{table}

\begin{table*}[t]
\caption{First evaluation round clean success using the initial perception pipeline on newly generated scenes (240 paired units per platform).}
\label{tab:initperc}
\centering\footnotesize
\setlength{\tabcolsep}{5pt}
\begin{tabular}{lccccc}
\hline
 & Hard Selection, & Hard Selection, & Perceived minus & Stratified Particles, & Gains over \\
Platform & perceived & simulator & simulator & perceived & four baselines \\
\hline
LIBERO-90 & 0.742 & 0.817 & $-0.075$ [$-0.146$, 0.000] & 0.771 & $+0.142$ to $+0.554$ \\
CALVIN & 0.429 & 0.850 & $-0.421$ [$-0.567$, $-0.275$] & 0.471 & $+0.204$ to $+0.450$ \\
\hline
\end{tabular}
\end{table*}

The obstacle cost and veto logic add only 2.0 to 3.1\,ms per decision.
Doob Jump takes 4.86 to 6.78 times the single-prefix stock base because it differentiates through the trajectory cost at every denoising step.
The extra runtime of Hard Selection comes from previewing alternatives on veto steps and encoding all candidate prefixes up front on every chunk.
Up-front prefix encoding adds almost no overhead on SmolVLA at 0.99x and modest overhead on X-VLA at 1.13x, while accounting for a 1.72x factor on \pihalf.
Encoding alternative prefixes only when a veto triggers would remove this overhead, though we report actual runtimes as executed.
Even without that optimization, Hard Selection runs faster per decision than both the 7B and 72B vision-language baselines.
During 72B timing, the model server shared the host at host load 65 to 76, compared with 15 to 50 during 7B runs.

\section{Additional Limitations}
\label{app:limits}

\textbf{Applicability and task scope.}
The method requires a low-level policy that follows changed subtask instructions and a fixed set of 3 to 5 in-distribution prompts rather than an open-ended planner.
On LIBERO, the stock checkpoint ignored single-object prompts and required LIBERO-90 fine-tuning.
The approach does not apply when a policy ignores prompt changes, as seen with SmolVLA on LIBERO-Object, or when a task lacks enough distinct alternatives, as in MetaWorld with one goal or RoboTwin with only two choices where Blind Replan and Hard Selection always pick the same fallback.
In our main runs, completing any eligible candidate counts as success.
In an earlier two-object sequential test requiring both items to be placed, the policy struggled to return for the blocked item after finishing the alternative first, leaving even the oracle subtask reference at 0.138 clean success with the first fine-tuned checkpoint and 0.375 with the second.
When only one of five candidates is blocked, gains over Blind Replan shrink to $+0.058$ and $+0.104$.
Our LIBERO-90 runs also share the same living-room layout, obstacle set, and fine-tuned checkpoint.

\textbf{Variants, baselines, and experimental details.}
Doob Jump is unstable across benchmarks and fell behind Blind Replan on the second LIBERO-90 scene.
All published baselines were re-implemented rather than run from official codebases.
Our re-implementation of English et al.\ did not reproduce its published success gain, and our BayesFP implementation follows the paper's score sign and Algorithm~1 rather than two details in the authors' code.
The vision-language baselines receive privileged visual overlays, and the 72B model is 4-bit AWQ quantized.
On CALVIN, the obstacle placement rule was revised once before freezing using calibration states disjoint from evaluation, and all methods ran under a shared ODE sampler rather than X-VLA's original sampling loop.
On LIBERO-90, re-checking vision-language prompts after adding text labels reused the 20 states seen in the first check, though the label format itself was developed on separate scenes.
Finally, our explanation of why the method works relies on empirical diagnostics rather than theory, and we did not directly compare first-switch accuracy between cost preview and vision-language selection.

\section{Perception Pipeline Details and First Evaluation}
\label{app:v1}

\textbf{Detector prompts and filtering.}
The detector receives two prompt groups.
The first group holds known color-plus-category phrases for the obstacles, which are \emph{blue moka pot}, \emph{milk carton}, \emph{wine bottle} and \emph{red coffee mug} on LIBERO-90.
On CALVIN they are \emph{green bottle}, \emph{grey carton}, \emph{white mug} and \emph{orange can}.
The second group holds the candidate objects and containers already named in the subtask instructions.
Each detection keeps its highest-scoring phrase if the score is at least 0.30.
Depth pixels are back-projected into world coordinates, retaining points 1 to 30\,cm above table height and masking out robot points using the robot's own geometric model and joint angles (equivalent to a URDF model on a physical robot).

\textbf{Evaluation details.}
Both benchmarks use 240 paired units (40 initial states across two and three obstacles and 3 seeds on LIBERO-90, and 40 initial states with 6 seeds on CALVIN).
For SayCan-style and Hi Robot-style, the red forbidden-zone shading is drawn from the perceived boxes, while candidate ID labels remain from the simulator as in the main benchmarks.
Clean success differences use the same 2,000-resample cluster bootstrap and two-sided 98.3\% intervals as the main benchmarks.

\textbf{First evaluation and revision.}
We evaluate two versions of the perception pipeline, each under criteria fixed before its runs.
In the first evaluation round using the initial perception pipeline on a separate set of newly generated scenes, both Hard Selection and Stratified Particles passed all eight paired baseline comparisons on both platforms.
Table~\ref{tab:initperc} summarizes the clean success rates and paired differences.
Inspecting the CALVIN gap in the first evaluation round traced failures to three sources.
False-positive boxes blocked clear candidates in 54 evaluation units, including 27 units where the robot arm was misdetected as a white mug.
Missed detections caused collisions in 30 units, and repeated vetoes from false boxes caused subtask oscillation in 20 units.
After inspecting its failures, we added three filtering rules to form the revised pipeline.
First, if robot pixels make up more than 30\% of a detection box and cover more than half of the visible robot pixels, we treat the detection as the arm and keep only remaining non-robot components no wider than 10\,cm.
Second, a colored candidate object deletes an obstacle box within 4\,cm as a self-detection only when at least 30\% of the candidate box matches that color.
Third, a detection is kept as an obstacle only when its top obstacle phrase score exceeds its top candidate phrase score by at least 0.10.
During development, we measured only detection accuracy on previously seen states, and then ran the confirmation round reported in Sec.~\ref{sec:percep} with the revised pipeline on completely new initial states and random seeds.

\textbf{Accuracy and effect of the revision.}
After 0.05\,m padding, the estimated boxes cover at least 90\% of the true obstacle in 94.5\% of LIBERO-90 cases and 96.3\% of CALVIN cases.
False-positive boxes average 1.64 per episode on LIBERO-90 and 1.00 on CALVIN, leaving all clear candidates covered by false boxes in only 3 of 240 LIBERO-90 episodes and 0 of 240 CALVIN episodes.
Comparing the revised pipeline against the initial one on the same confirmation units gives 0.000 [$-0.017$, 0.025] on LIBERO-90 and $+0.038$ [$-0.004$, 0.104] on CALVIN, neither statistically significant.
The clearest effect of the revision is cutting false boxes on CALVIN from 1.59 to 1.00 per episode and eliminating episodes where false boxes covered every clear candidate (down from 30 to 0).

\end{document}